\documentclass[10pt,twocolumn,letterpaper]{article}
\usepackage[final]{cvpr}
\usepackage{graphicx,amsmath,amssymb,booktabs,microtype}
\usepackage{booktabs,array,tabularx}
\definecolor{cvprblue}{rgb}{0.21,0.49,0.74}
\usepackage{xcolor}
\usepackage{colortbl}

\definecolor{TableBlue}{RGB}{48,91,132}
\definecolor{TableYellow}{RGB}{255,249,225}

\usepackage[pagebackref,breaklinks,colorlinks,allcolors=cvprblue]{hyperref}
\usepackage{multirow}
\newcommand{\red}[1]{\textcolor{red}{#1}}
\def\confName{CVPR}
\def\confYear{2027}
\title{Two Birds, One Token: A Shared Representation for Unified World Modeling and Policy Learning in Minecraft}
\author{
Hang Yin$^{1,2,3*}$ \quad
Zongwei Huo$^{1,2,3*}$ \quad
Junfu Pu$^{3\dagger}$ \quad
Guangzhi Wang$^{3\dagger}$ \\
Xiaodong Cun$^{3,4}$ \quad
Xin Li$^{5}$ \quad
Ying Shan$^{3}$ \quad
Junchi Yan$^{1,2\ddagger}$ \\[0.5em]
{\normalsize $^{1}$Shanghai Jiao Tong University
\quad $^{2}$SII \quad}
{\normalsize $^{3}$Tencent ARC Lab
\quad $^{4}$Great Bay University} \\
{\normalsize $^{5}$Shanghai Artificial Intelligence Laboratory} \\[0.3em]
{\small $^{*}$Equal contribution.
\quad $^{\dagger}$Co-project leads.
\quad $^{\ddagger}$Corresponding author.}
}
\begin{document}
\maketitle

\begin{abstract}
Minecraft game agents must understand how their actions change the scene and respond with low latency. Discrete autoregressive world models offer a way to predict these changes, but long token sequences limit generation efficiency, and separate image and action segments complicate parallel decoding across frames. To address these challenges, we propose a novel framework that represents visual observations and controls with shared discrete tokens. Built on a pretrained visual tokenizer, our model uses action-conditioned feature modulation to scale and shift hidden image-feature channels, incorporating action information before quantization. Both the frame and its associated controls can then be recovered from the same tokens. To compress this representation, we first train a convolutional branch that aggregates local features into a smaller, regular spatial grid. We then freeze this branch and train a Q-Former branch to predict a residual correction that enriches the compressed representation with global context. The resulting regular grid supports spatiotemporal diagonal decoding. Our tokenizer supports $2\times$ and $4\times$ token compression. Experiments on Minecraft gameplay show that our $2\times$ world model achieves state-of-the-art visual prediction quality and comparable action prediction accuracy among the evaluated methods. With spatiotemporal diagonal decoding, our model achieves 14.5 FPS with $2\times$ compression and 18.6 FPS with $4\times$ compression, approaching the 20 FPS target for real-time streaming.
\end{abstract}

\section{Introduction}
Game-playing has long provided a testbed for learning and decision-making. Landmarks include AlphaGo~\cite{silver2016alphago} and Deep Q-Network (DQN)~\cite{mnih2015human} in Atari games. Substantial progress has been made in 2D game environments with relatively simple spatial structure. Generalist agents such as Gato~\cite{reed2022generalist} further demonstrate that a single policy can handle diverse tasks, including Atari games. Recent interactive benchmarks such as ARC-AGI-3~\cite{arcprize2026arcagi3} extend the setting to agents that explore unfamiliar environments and infer how they work. Moving to 3D environments introduces additional demands: agents must reason about three-dimensional relationships and changing viewpoints while tracking how their actions affect subsequent observations. These make 3D games a useful testbed for embodied intelligence.

Among 3D games, Minecraft has already been studied in some depth, since exploration, navigation, resource gathering, and construction can all be studied in the same environment~\cite{guss2019minerl,fan2022minedojo}. This makes it a valuable research platform, with methods developed in Minecraft potentially applicable to other settings. Although evaluations and metrics for this setting have already been studied~\cite{guo2025mineworld}, current systems still remain some distance from \textit{real-time streaming}, which requires agents to \textit{understand their surroundings, observe the effects of their actions, and respond with sufficiently low latency to sustain interaction}.
\begin{figure}[t]
    \centering
    \includegraphics[width=\columnwidth]{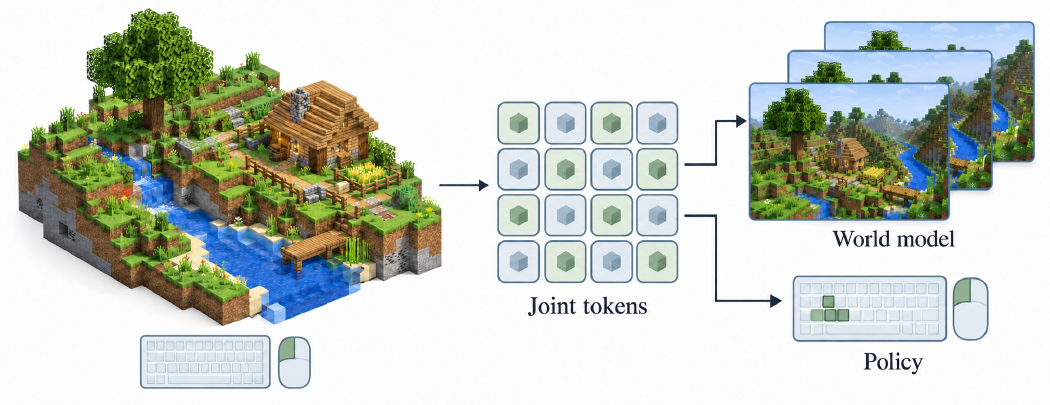}
    \caption{A shared representation for world modeling and policy learning. Visual observations and keyboard and mouse controls are encoded into joint discrete tokens.}
    \label{fig:teaser}
    \vspace{-10pt}
\end{figure}

One route to developing a game agent is to train an existing model further. JARVIS-VLA~\cite{li2025jarvisvla}, for example, post-trains a vision--language model to map instructions and observed frames to keyboard and mouse controls. However, it cannot predict in advance how an action will change the scene, as a world model can. It never generates future frames, and would perform worse on long-horizon tasks.  

\begin{figure}[t]
    \centering
    \captionsetup[subfigure]{font=normalsize,labelfont=normalfont,
        skip=1pt,justification=centering}
    \begin{subfigure}[b]{0.24\textwidth}
        \centering
        \includegraphics[width=\linewidth]{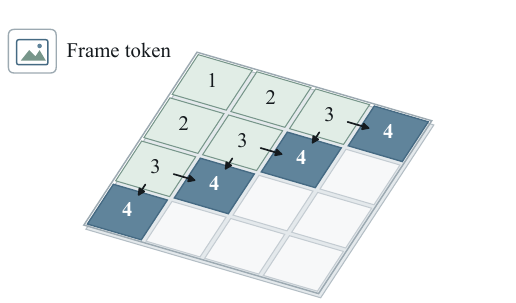}
        \caption{2D diagonal decoding}
        \label{fig:diagonal_2d}
    \end{subfigure}%
    \begin{subfigure}[b]{0.24\textwidth}
        \centering
        \includegraphics[width=\linewidth]{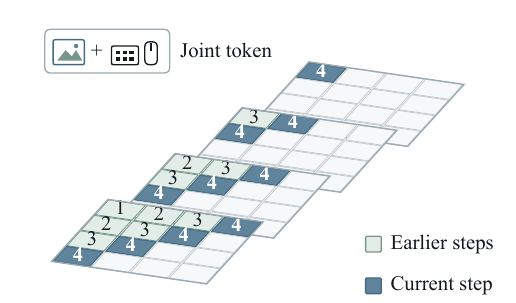}
        \caption{3D diagonal decoding}
        \label{fig:diagonal_3d}
    \end{subfigure}
    \caption{2D and 3D diagonal decoding. (a) Within one frame, tokens on the same spatial diagonal share a decoding step. (b) The same step index continues across consecutive frames.}
    \label{fig:diagonal_decoding_comparison}
    \vspace{-10pt}
\end{figure}

World models learn how observations evolve in response to actions~\cite{ha2018worldmodels}. A model may output a full action sequence, yet in physical interaction, an unfinished action leaves the scene unchanged. A world model more accurately captures an action's real feedback and therefore narrows the gap between planning and execution. Recent generative models have applied this approach to interactive visual environments~\cite{bruce2024genie,chen2024diffusionforcing,decart2024oasis}. MineWorld~\cite{guo2025mineworld} demonstrates the feasibility of a discrete route and provides a basis for further token compression and faster decoding. Extending its 2D spatial diagonal decoding in Fig.~\ref{fig:diagonal_decoding_comparison} (a) to 3D spatiotemporal decoding in Fig.~\ref{fig:diagonal_decoding_comparison} (b), while preserving an acceptable level of output quality, could improve generation efficiency within the existing next-token prediction framework.

Adapting diagonal decoding to spatiotemporal prediction presents two challenges. \textit{First, how can actions and visual observations be integrated to capture spatiotemporal locality?} Spatial diagonal decoding exploits dependencies between nearby positions within a frame. Extending this idea across frames requires accounting for the actions that connect successive observations: the current visual state and the associated action jointly provide the context for predicting the next state. 
We therefore seek a shared representation of visual observations and actions that encodes their relationship and provides a consistent structure for prediction. 

\textit{Second, how can the token sequence be shortened while retaining a regular spatial grid and limiting the loss of reconstruction quality?} Under next-token prediction (NTP), representing each frame with many tokens increases sequence length and autoregressive generation cost. Although further compression is desirable~\cite{oord2017vqvae,esser2021taming, yu2024titok}, reducing token count alone is insufficient for our decoding scheme. The compressed representation must retain a regular spatial layout such that neighboring positions remain explicitly defined, while preserving visual and action information needed for reconstruction and subsequent prediction.

To address the \textit{first} challenge, we fuse action embeddings with visual features before quantization, so that successive frame--action pairs share the same representation. This design is motivated by the close relationship between visual information gathering and ongoing actions in natural behavior~\cite{hayhoe2005eye}. A pretrained IBQ encoder~\cite{shi2025ibq} extracts visual features, while camera motion and button states are encoded separately and combined into an action embedding. FiLM~\cite{perez2018film} uses this embedding to scale and shift the visual feature channels. The resulting joint tokens can be decoded into both the frame and its associated controls. This places visual and action information in a common spatial grid for subsequent temporal prediction, as illustrated in Fig.~\ref{fig:teaser}.

To address the \textit{second} challenge, we compress the joint feature grid using two branches trained in stages. A convolutional branch first aggregates local features into a smaller, regular spatial grid, retaining a consistent spatial layout across frames. We then freeze this branch and train a Q-Former branch to predict a residual correction. Following the query-based aggregation mechanism in BLIP-2~\cite{li2023blip2}, learned queries attend to all spatial positions in the joint feature grid and aggregate information beyond local neighborhoods. The correction is added to the convolutional output to refine the compressed representation with global context. The combined features are quantized using the IBQ codebook, reducing the tokens per frame, corresponding to $2\times$ or $4\times$ compression, respectively. An expansion module restores the latent grid size required by the pretrained image decoder, while the action decoder reads the joint tokens directly.

Together, these designs provide a shared structure for spatiotemporal diagonal decoding. Compression reduces the token count while retaining an explicit spatial grid, and each frame grid carries both visual and action information. We assign tokens to decoding steps according to their spatial and temporal indices. Tokens assigned to the same step can then be generated in parallel across spatial positions and frames.

We evaluate the proposed framework through tokenizer reconstruction, autoregressive prediction, and decoding efficiency. Using approximately half as many training frames as MineWorld, our autoregressive model with $2\times$ token compression achieves higher PSNR and lower LPIPS on the shared VPT and MineRL evaluation sets. Action prediction is mixed: our model slightly improves button-combination accuracy and button F1 on MineRL but scores lower on camera accuracy and all three action metrics on VPT. Our contributions are as follows:

($1$) We introduce a joint visual–action tokenizer that encodes visual observations and controls into shared discrete tokens, supporting $2\times$ and $4\times$ token reduction. ($2$) We investigate autoregressive modeling with these compressed joint tokens for visual and action prediction. With approximately half the baseline's training frames, our model achieves higher visual prediction quality and competitive action prediction. ($3$) We adapt spatiotemporal diagonal decoding to the compressed joint representation, enabling parallel generation across spatial positions and frames. With $2\times$ token compression, this schedule reaches approximately 14.5 FPS, and 18.6 FPS with $4\times$ compression, approaching the 20 FPS target for real-time streaming.

\section{Related Work}
\label{sec:related_work}

\subsection{Discrete Tokenizers for VA Representations}
\textbf{Visual Tokenizer.}
Discrete tokenization connects high-dimensional observations to
sequence modeling by representing them with codebook indices.
VQ-VAE~\cite{oord2017vqvae} learns discrete latent representations followed by an autoregressive prior, while VQGAN~\cite{esser2021taming} combines perceptually rich visual
codes with Transformer-based generation. Subsequent work improves either representation capacity or token efficiency. Residual quantization~\cite{lee2022rq}, FSQ~\cite{mentzer2024fsq}, and MAGVIT-v2~\cite{yu2024magvit2} explore stacked codes, fixed scalar levels, and lookup-free quantization. IBQ~\cite{shi2025ibq} improves codebook utilization through differentiable index assignments, while TiTok~\cite{yu2024titok} replaces two-dimensional grids with compact one-dimensional codes. These developments motivate reusing pretrained visual tokenizers while reducing the sequence length required for generation.

\textbf{Visual-Action Tokenizer.}
Beyond visual content, tokenizers for interactive environments must also represent actions.
RT-1~\cite{brohan2022rt1} discretizes control dimensions, while RT-2~\cite{brohan2023rt2} and OpenVLA~\cite{kim2024openvla} integrate discretized actions with vision--language sequence modeling. BeT~\cite{shafiullah2022bet}, VQ-BeT~\cite{lee2024vqbet}, and FAST~\cite{pertsch2025fast} represent actions through clustering with offsets, learned vector quantization, and frequency-domain compression, respectively. OmniJARVIS~\cite{wang2024omnijarvis} encodes observation--action trajectories into discrete behavior tokens. MineWorld~\cite{guo2025mineworld} uses separate tokenizers for
visual observations and actions. Discrete-WAM~\cite{yao2026discretewam} separately tokenizes visual observations and control actions, then jointly models the resulting token streams within a shared discrete sequence space.
In our approach, frame features and action embeddings are fused before compression and quantization. Building on a pretrained IBQ tokenizer, we obtain a compact shared representation that preserves information for both frame reconstruction and action recovery.

\subsection{Minecraft Modeling and Prediction}
Minecraft provides an open-ended environment for visual prediction, controllable generation, and decision-making.

\textbf{Continuous Representations.}
Diffusion Forcing~\cite{chen2024diffusionforcing}
combines causal sequence prediction with independently
sampled noise levels, demonstrating long-horizon video
generation on Minecraft.
Oasis~\cite{decart2024oasis} builds an interactive
generative environment with a Transformer-based spatial
autoencoder and an action-conditioned latent diffusion
backbone.
These methods model visual dynamics through continuous
representations and generate future frames through
denoising.
Oasis also generates frames autoregressively over time,
showing that temporal autoregression is compatible
with continuous diffusion-based generation.

Although Oasis~\cite{decart2024oasis} demonstrates
real-time generation with an optimized inference stack,
its official report identifies serving cost and further
scaling as practical challenges.

\textbf{Discrete Representations.}
An alternative route represents observations and actions
with discrete tokens and learns their dependencies through
autoregressive sequence modeling.
MineWorld~\cite{guo2025mineworld} interleaves separately
tokenized observations and actions, and trains a
visual--action Transformer with next-token prediction.
Its parallel diagonal decoding accelerates visual
generation, making it a closely related reference for
efficient autoregressive world modeling.
On the policy side, OmniJARVIS~\cite{wang2024omnijarvis}
integrates discrete behavior tokens into autoregressive
multimodal sequences and executes them through a
token-conditioned policy decoder.
Complementing these approaches,
JARVIS-VLA~\cite{li2025jarvisvla} studies post-training
vision--language models for keyboard-and-mouse control.

We adopt the discrete-token route with inference latency
and future real-time streaming applications in mind.
Discrete sequences allow us to build on established
autoregressive inference infrastructure, while our joint
token compression reduces the number of tokens to be
predicted.

\section{Action \& Frame Joint Modeling}
\paragraph{Overview.} We encode the game information at each time step into a set of shared tokens, so that every token jointly carries the player’s action sequence and the visual change of the current frame. An autoregressive model trained with NTP on these tokens can therefore predict both the frame's visual change and the action policy to follow the history.

\begin{figure*}[t]
\centering
\includegraphics[width=\textwidth]{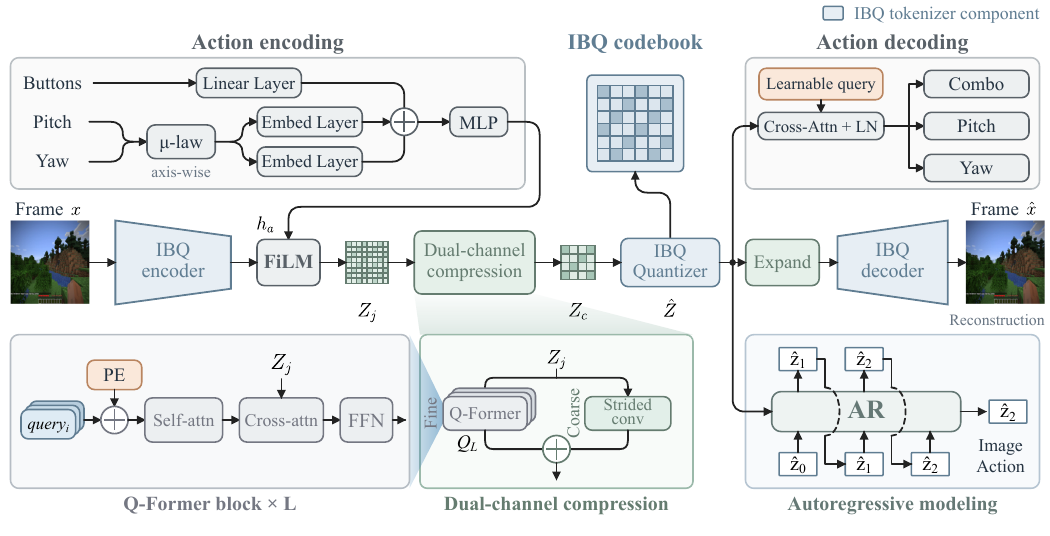}
\caption{Overview of the single-frame image--action tokenizer and spatial compressor. The illustration shows $4\times$ compression path with $2\times2$ convolution; the $2\times$ path uses a $1\times2$ strided convolution.}
\vspace{-10pt}
\label{fig:method}
\end{figure*}

\label{sec:action_encoding}
\subsection{Encoding}
We represent an associated action as $(\mathrm{button},\,\mathrm{pitch},\,\mathrm{yaw})$, comprising simultaneous button states and two discretized camera increments. We encode camera motion and button states separately. Their representation is then fused with that of the image and passed to the quantizer.
\subsubsection{Action encoding}
\paragraph{Camera motion.} Following the VPT-style $\mu$-law discretization~\cite{baker2022vpt}, we encode pitch and yaw separately. Let $\delta$ be the pose-derived angular increment for either axis. With a clipping range $M=10^\circ$ and $\mu=20$, we compute
\begin{equation}
\operatorname{clip}(\delta,-M,M)=
\begin{cases}
-M, & \delta<-M,\\
\delta, & -M\leq\delta\leq M,\\
M, & \delta>M.
\end{cases}
\end{equation}
Camera-motion increments are first normalized, transformed into \([-1, 1]\) by a \(\mu\)-law, and discretized by $c(\delta) =\operatorname{round}\!\left(10s_\mu(\delta)+10\right)$.
\begin{equation}
\begin{aligned}
\bar\delta &= \frac{\operatorname{clip}(\delta,-M,M)}{M},\,\,
s_\mu(\delta) =
\operatorname{sgn}(\bar\delta)
\frac{\log(1+\mu|\bar\delta|)}{\log(1+\mu)}.
\notag
\end{aligned}
\label{eq:camera_bins}
\end{equation}
This yields 21 bins, indexed from 0 to 20, with bin 10 representing zero motion. We use separate learned embedding tables $\mathbf E_{\mathrm{pitch}},\mathbf E_{\mathrm{yaw}}\in\mathbb{R}^{21\times256}$ for the two axes.
\vspace{-10pt}
\paragraph{Button states.}
The ten retained controls are \{$\mathrm{forward}$, $\mathrm{back}$, $\mathrm{left}$, $\mathrm{right}$, $\mathrm{sprint}$, $\mathrm{sneak}$, $\mathrm{jump}$, $\mathrm{drop}$, $\mathrm{attack}$, $\mathrm{use}$\}; the last two are mouse buttons. We represent their states as a multi-hot vector $b\in\{0,1\}^{10}$, where $b_j=1$ if control $j$ is active. Several entries can be active at the same time. A bias-free linear layer sums the embeddings of active controls $e_b=W_b b=\sum_{j=1}^{10}b_jw_j, W_b\in\mathbb{R}^{256\times10}$. We then combine the button and camera representations and apply a two-layer MLP to obtain the final action representation $h_a$:
\begin{equation}
\begin{aligned}
v_a &= e_b+\mathbf E_{\mathrm{pitch}}[c^{\mathrm{pitch}}]
              +\mathbf E_{\mathrm{yaw}}[c^{\mathrm{yaw}}],\\
h_a &= \mathrm{MLP}(v_a)= W_2\operatorname{GeLU}(W_1v_a+d_1)+d_2.
\notag 
\end{aligned}
\label{eq:action_embedding}
\end{equation}

\subsubsection{Simultaneous frame encoding}
We use an ImageNet-pretrained IBQ encoder~\cite{shi2025ibq} $\mathrm{Enc}_\text{img}(\cdot)$ to extract a continuous feature grid from a preprocessed RGB frame $x$:
\begin{equation}
Z=\mathrm{Enc}_\text{img}(x)\in\mathbb{R}^{C\times16\times16},\qquad C=256.
\label{eq:frame_features}
\end{equation}
The feature grid is subsequently fused with the action embedding $h_a$. 

\subsection{Fusion with FiLM}
\label{sec:joint_fusion}
For a preprocessed RGB frame, the pretrained image encoder produces $Z\in\mathbb{R}^{C\times16\times16}$, with $C=256$. We inject $h_a$ through feature-wise linear modulation (FiLM)~\cite{perez2018film}. A two-layer MLP predicts channel-wise modulation parameters:
\begin{equation}
[\gamma(a);\beta(a)]=f_{\mathrm{FiLM}}(h_a),
\qquad \gamma(a),\beta(a)\in\mathbb{R}^{C}.
\end{equation}
Our implementation uses a residual form,
\begin{equation}
(Z_j)_{c,u,v}=Z_{c,u,v}
+\gamma_c(a)\operatorname{GN}(Z)_{c,u,v}
+\beta_c(a),
\label{eq:residual_film}
\end{equation}
where GN is non-affine GroupNorm. The same channel parameters are broadcast over all spatial positions.

The joint action representation is injected into the image latent by FiLM. Conditioned on the action, it predicts a scale and a shift for each channel of the image features; both are shared across the feature grid and specify how that action rescales and offsets the channel. The scale is applied to a non-affine GroupNorm of the image features, the shift is added, and the original image latent is kept as a residual before quantization.

\subsection{Dual-channel token coarse-to-fine compression}
We compress $Z_j$ with a local convolution and a global Q-Former. The convolution performs a preliminary feature extraction and preserves the causal order of the tokens. The Q-Former then learns the globally compressible structure of the frame: it aggregates long-range information and refines this coarse compression.
\begin{equation}
Z_c=\underbrace{B_\theta(Z_j)}_{\text{coarse}}+\underbrace{\operatorname{reshape}(\tanh(W_oQ_L))}_{\text{fine}}.
\end{equation}
\vspace{-10pt}
\paragraph{Convolution Channel.} A shared strided convolution maps $Z_j\in\mathbb{R}^{256\times16\times16}$ to the coarse compressed representation $B_\theta(Z_j)$. Each non-overlapping $k\times2$ neighborhood is reduced to one token, so the token count falls to $1/(2k)$.
\vspace{-10pt}
\paragraph{Q-Former Channel.} An optional Q-Former uses learned queries with positional embeddings. Each block applies query self- \& cross-attention to all 256 positions of the same frame, and an MLP. 

Finally, we quantize it with the IBQ codebook of 16,384 entries of width 256. Quantization $\mathcal{Q}(\cdot)$ uses the codebook of a pretrained IBQ, and the decoder reconstructs the image using weights tied to it. When compression is enabled, the quantized grid is smaller than the shape of the pretrained decoder, so we insert an expansion module for adaptation. 
\begin{equation}
\widehat Z=\mathcal{Q}(Z_{\mathrm{c}}).
\end{equation}
\subsection{Decoding}
\label{sec:joint_decoding}
We recover actions and images through two branches.
The action decoder directly reads the quantized
grid $\widehat Z$, whereas the image decoder
receives the expanded representation $U$ for utilization of pretrained weights.

\subsubsection{Frame reconstruction}
We reconstruct the RGB frame from the expanded
representation $U$ using the pretrained IBQ
decoding module:
\begin{equation}
\widehat x
=
\mathrm{Dec}_{\mathrm{img}}(U)
\in\mathbb{R}^{3\times256\times256}.
\label{eq:frame_reconstruction}
\end{equation}
Here $\mathrm{Dec}_{\mathrm{img}}$ is initialized from the pretrained IBQ tokenizer. 

\paragraph{Expanded representation.}
The expansion fills the gaps by copying. Along each axis, every token is followed by duplicates of itself with a number of expansion factors. 

The pretrained image decoder expects a latent grid
of size $H\times W$. We therefore expand the quantized representation $\widehat Z$ through spatial replication and a learnable residual mapping. Let $r_h=H/H_c$ and $r_w=W/W_c$ denote the integer expansion factors along the two spatial dimensions. The replication is strictly defined as:
\begin{equation}
\bigl[\mathcal{R}_{r_h,r_w}(Z)\bigr]_{i,j}
=
Z_{\lfloor i/r_h\rfloor,\lfloor j/r_w\rfloor},
\label{eq:spatial_replication}
\end{equation}
where the spatial index $i$ starts from zero. The expanded representation is then $U_0 = \mathcal{R}_{r_h,r_w}(\widehat Z)$.
\begin{equation}
\begin{aligned}
U &= U_0+F_\phi(U_0),
\end{aligned}
\label{eq:latent_expansion}
\end{equation}
where $U_0,U\in\mathbb{R}^{C\times H\times W}$.
Spatial replication restores the latent resolution,
while the shape-preserving residual mapping
$F_\phi$ adapts the replicated features to the
pretrained image decoder.
We implement $F_\phi$ as a $3\times3$ convolution for expansion factors $(r_h,r_w)=(1,2)$ and $(2,2)$. It restores grids compressed by factors of two and four, respectively.

\subsubsection{Action reconstruction}
\paragraph{Query-based readout.}
Let $\{u_i\}_{i=1}^{N}$ denote the vectors in
$\widehat Z$, where $N=H_cW_c$.
A learned query $q\in\mathbb{R}^{C}$ aggregates
action information through single-head attention:
\begin{equation}
\begin{aligned}
k_i &= W_k u_i+d_k,\qquad
v_i=W_v u_i+d_v,\qquad u_i\in \widehat Z.\\
\alpha_i &=
\frac{\exp(q^\top k_i/\sqrt{C})}
{\sum_{\ell=1}^{N}\exp(q^\top k_\ell/\sqrt{C})},\qquad \hat{h}_a = \operatorname{LN}
\left(\sum_{i=1}^{N}\alpha_i v_i\right).
\notag
\end{aligned}
\label{eq:action_readout}
\end{equation}

\paragraph{Action decoding.}
Three classification heads predict the button
combination and the two camera bins:
\begin{equation}
\begin{aligned}
p_{\mathrm{combo}}
&=\operatorname{softmax}
  (W_{\mathrm{combo}}\hat{h}_a+d_{\mathrm{combo}}),\\
p_r
&=\operatorname{softmax}(W_r\hat{h}_a+d_r),
\quad r\in\{\mathrm{pitch},\mathrm{yaw}\}.\notag
\end{aligned}
\label{eq:action_heads}
\end{equation}
The combination head has 221 classes, and each
camera head has 21 classes. Thus the decoded button is $\hat{b}={\arg\max}_k\;p_{\mathrm{combo}}(k)$ with camera motion: 
\begin{equation}
\begin{aligned}
\hat{c}^{\mathrm{pitch}},\, \hat{c}^{\mathrm{yaw}}={\arg\max}_j\;
  p_\text{pitch}(j),\;{\arg\max}_j\;
  p_\text{yaw}(j).\notag
\end{aligned}
\label{eq:decoded_actions}
\end{equation}
We map each combination class to a ten-dimensional multi-hot button vector, allowing a single prediction to recover multiple
simultaneously active controls. The camera predictions represent the discretized pitch and yaw increments.

\subsection{Tokenizer Training Objective}
\label{sec:tokenizer_objective}
We supervise the tokenizer through the shared quantized representation. The objective is a weighted sum of action \& frame reconstruction and codebook regularization terms:
\begin{equation}
\begin{aligned}
\mathcal{L}_{\mathrm{tok}}={}&\lambda_{\mathrm{pix}}\mathcal{L}_{\mathrm{pix}}
+\lambda_{\mathrm{perc}}\mathcal{L}_{\mathrm{perc}}
+\lambda_{\mathrm{act}}\mathcal{L}_{\mathrm{act}}
+\lambda_{\mathrm q}\mathcal{L}_{\mathrm q}
.\notag
\end{aligned}
\label{eq:exp_total_loss}
\end{equation}
The image losses combine pixel-wise $L_1$ error with Learned Perceptual Image Patch Similarity (LPIPS)~\cite{zhang2018lpips}, a perceptual distance computed from pretrained visual features:
\begin{equation}
\begin{aligned}
\mathcal{L}_{\mathrm{pix}}&=\mathbb{E}\lvert x-\widehat x\rvert,\quad\mathcal{L}_{\mathrm{perc}}=\operatorname{LPIPS}(x,\widehat x)\red{.}
\end{aligned}
\label{eq:tokenizer_image_losses}
\end{equation}
We keep the LPIPS network frozen, while gradients through its features supervise the reconstructed image. Action reconstruction supervises the predicted combination $\widehat k$, pitch $\widehat c^{\mathrm{pitch}}$, and yaw $\widehat c^{\mathrm{yaw}}$ against their targets:
\begin{equation}
\begin{aligned}
\mathcal{L}_{\mathrm{act}}=\lambda_{\mathrm{b}}\operatorname{CE}(\widehat b,b)+
\sum_{r\in\{\mathrm{pitch},\mathrm{yaw}\}}
\lambda_r\operatorname{CE}(\hat{c}^{\,r},c^r).\notag
\end{aligned}
\label{eq:exp_action_loss}
\end{equation}
Here CE denotes cross-entropy. The $\lambda$ coefficients are nonnegative loss-weight hyperparameters. The codebook regularization terms $\mathcal{L}_{\mathrm q}$ is consistent with that of the original paper~\cite{shi2025ibq}. 

\section{Autoregressive Modeling}
\label{sec:ar_modeling}
\paragraph{Sequence modeling.}
The intended second stage learns an autoregressive model over serialized joint codes. Let $\hat z_{1:L}$ be a target code sequence. The autoregressive factorization is
\begin{equation}
p_\theta(\hat z_{1:L})
=\prod_{\ell=1}^{L}
p_\theta(\hat z_\ell\mid \hat z_{<\ell})\red{,}
\label{eq:ar_factorization}
\end{equation}
and the training loss is the mean next-token cross-entropy,
\begin{equation}
\label{eq:ar-loss}
\mathcal{L}(\theta)
= -\frac{1}{L-1}\sum_{i=1}^{L-1}\log p_\theta(\hat z_{i+1}\mid \hat z_{\le i}).
\end{equation}

\begin{figure}[t]
    \centering
    \includegraphics[width=1.05\linewidth]
        {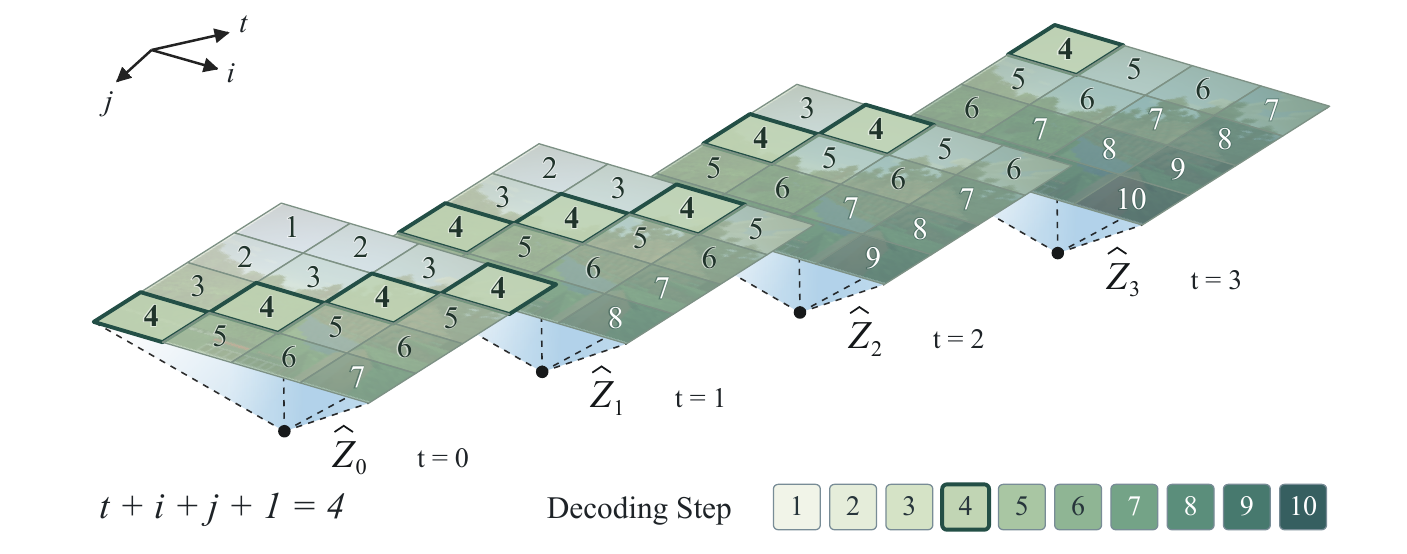}
    \caption{3D diagonal decoding. Highlighted tokens
    satisfy $t+i+j+1=4$ and are decoded in parallel
    across four frames.}
    \label{fig:3d_diagonal}
    \vspace{-10pt}
\end{figure}

\paragraph{3D Diagonal Decoding Speedup.}
As illustrated in Fig.~\ref{fig:3d_diagonal},
we extend spatial diagonal decoding to time.
A joint token at position $(t,i,j)$ is assigned to
step $s=t+i+j+1$. Tokens sharing the same step are
generated in parallel, conditioned on earlier steps,
allowing decoding to overlap across frames.
\vspace{-10pt}
\section{Experiments}
\label{sec:experiments}
We first introduce the setups and metrics. We then report VA tokenizer and Minecraft world prediction performance, followed by an analysis of token throughput and interactive latency. Then, ablation studies examine the dual channels. Finally, visualization analyzes the specific cases and shows our model learned the joint dynamics of simultaneous action and image changes in Minecraft.
\vspace{-10pt}
\paragraph{Datasets.} We train on an approximately 1,000-hour subset of the
VPT contractor archive~\cite{baker2022vpt}, containing roughly half as many training frames as the baseline. We first train the joint tokenizer on recorded frame--action pairs, then encode the sequences into
discrete tokens for autoregressive training.
The extract is divided into train/validation/test splits at an approximately 90\%/5\%/5\% ratio, with 647,770/37,523/34,865 non-overlapping 128-frame windows, respectively. Validation is used for checkpoint selection, and both systems are evaluated on the same held-out
test inputs. 

\vspace{-5pt}
\begin{table*}[t]
\centering\small
\setlength{\tabcolsep}{4pt}
\setlength{\aboverulesep}{0pt}
\setlength{\belowrulesep}{0pt}
\renewcommand{\arraystretch}{1.15}
\begin{tabularx}{\textwidth}{@{}Xrrrrrrr@{}}
\toprule
Method & Tokens $\downarrow$ & Val PSNR $\uparrow$ & Test PSNR $\uparrow$
& LPIPS $\downarrow$ & Combo acc.\ $\uparrow$
& Button F1 $\uparrow$ & Camera acc.\ $\uparrow$ \\
\midrule
MineWorld tokenizer
& \cellcolor{TableBlue!32}336
& \cellcolor{TableBlue!18}29.241
& \cellcolor{TableBlue!18}28.363
& \cellcolor{TableBlue!18}0.17219
& NA & NA & NA \\

Ours Joint tokenizer (uncompressed)
& \cellcolor{TableBlue!23}\textbf{256}
& \cellcolor{TableBlue!32}\textbf{30.432}
& \cellcolor{TableBlue!32}\textbf{29.146}
& \cellcolor{TableBlue!32}\textbf{0.15631}
& \cellcolor{TableYellow}\textbf{$\approx$ 100\%}
& \cellcolor{TableYellow}\textbf{$\approx$ 100\%}
& \cellcolor{TableYellow}\textbf{$\approx$ 100\%} \\
\midrule
Ours (compressed $2\times$)
& \cellcolor{TableBlue!12}128
& \cellcolor{TableBlue!15}29.130
& \cellcolor{TableBlue!10}26.536
& \cellcolor{TableBlue!10}0.19855
& \cellcolor{TableYellow}\textbf{$\approx$ 100\%}
& \cellcolor{TableYellow}\textbf{$\approx$ 100\%}
& \cellcolor{TableYellow}\textbf{$\approx$ 100\%} \\

Ours (compressed $4\times$)
& \cellcolor{TableBlue!3}64
& \cellcolor{TableBlue!3}27.002
& \cellcolor{TableBlue!3}24.624
& \cellcolor{TableBlue!3}0.26668
& \cellcolor{TableYellow}\textbf{$\approx$ 100\%}
& \cellcolor{TableYellow}\textbf{$\approx$ 100\%}
& \cellcolor{TableYellow}\textbf{$\approx$ 100\%} \\
\bottomrule
\end{tabularx}
\caption{Video Action Tokenizer Comparison. NA denotes that the model has no corresponding
action-reconstruction head.}
\label{tab:tokenizer_overall}
\vspace{-10pt}
\end{table*}
\vspace{-5pt}
\paragraph{Baselines.}
We organize comparisons into two groups. (i) \textit{Video Action Tokenizer}: Pretrained IBQ~\cite{shi2025ibq} provides the visual-tokenizer reference, and MineWorld~\cite{guo2025mineworld} provides a separate visual/action-token reference.
(ii) \textit{Minecraft World Prediction} compares our $2\times$ \& $4\times$ tokenizer-then-autoregressive pipelines with the MineWorld baseline in image quality and action accuracy. 
\vspace{-10pt}
\paragraph{Implementation.} Frames are firstly resized to $256\times256$ and paired with the preceding action record, $(x_t,a_{t-1})$. Actions include 10 button states and 21 camera bins per axis. We keep the selected tokenizer fixed when producing the token sequences. (i) \textit{Tokenizer}: The image encoder, codebook, and image decoder are initialized from pretrained IBQ with 16,384 entries of width 256. The tokenizer uses AdamW, 500 warm-up updates, and an EMA decay of 0.999. Image modules use a learning rate of $10^{-4}$; action modules and FiLM use $2\times10^{-4}$. The proposed compression schedule first learns the convolution branch, then freezes it and trains only the Q-Former. (ii) \textit{Autoregressive}: We adopt the Qwen3-0.6B Transformer block architecture with M-RoPE without loading pretrained weights, and adjust its hyperparameters to match those of the MineWorld 700M AR model. We replace the vocabulary with our tokenizer's codebook. The frozen tokenizer's decoder is used to generate videos. 
\vspace{-10pt}
\paragraph{Metrics.} The tokenizer is measured by the reconstruction quality of its encoding, and the autoregressive model by the accuracy of NTP. (i) \textit{Tokenizer}: We report frame-averaged PSNR for image reconstruction. LPIPS~\cite{zhang2018lpips} measures perceptual reconstruction error. For action reconstruction, we will report exact button-combination accuracy (Combo acc.) with per-button macro-F1 (Button F1), and pitch/yaw bin accuracy (Camera acc.). (ii) \textit{Autoregressive prediction}: For future-frame prediction, we will report PSNR and LPIPS at specified rollout horizons under recorded action conditioning. For causal action prediction, action accuracy and F1 are reported using only the available observation/action history. 

\subsection{Overall Results}
\paragraph{Video Action Tokenizer Comparison.}
Table~\ref{tab:tokenizer_overall} summarizes the available visual reconstruction results. Relative to the uncompressed 256-token baseline, the 128-token model reduces the token count by half with a $1.302\,dB$ drop in PSNR; the 64-token model uses one quarter with a $3.430\,dB$ drop. Action reconstruction accuracy remains close to 100\% across different compression ratios, suggesting that our method effectively preserves action information during compression. Before compression, our method surpasses MineWorld in image quality while using fewer tokens. Compression leads to an expected decline in image quality, but we consider this trade-off acceptable.
\begin{figure}[htbp]
    \centering
    \includegraphics[width=0.48\textwidth]
        {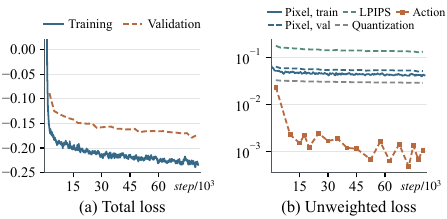}
    \caption{Tokenizer training dynamics on the extract: (a) training and validation losses;
    (b) individual loss terms before weighting.}
    \label{fig:hyv9_training}
    \vspace{-10pt}
\end{figure}
\vspace{-10pt}
\paragraph{Tokenizer training dynamics.}
Figure~\ref{fig:hyv9_training} shows the tokenizer
training dynamics on the datasets of 256 tokens. Training and validation objectives decrease rapidly during the initial updates and improve more gradually thereafter. The action reconstruction loss drops substantially, while the pixel and perceptual losses decrease more slowly. This suggests remaining room for optimizing the action objective under the current training budget. The diversity of action–scene combinations may contribute to this behavior, motivating further experiments with larger datasets and longer training. Meanwhile, the measured PSNR also improves as training proceeds, with progressively smaller gains at later stages. Given its logarithmic definition, each additional gain in PSNR requires a further proportional reduction in reconstruction MSE, highlighting the continued error reduction needed to improve reconstruction quality.

\begin{table}[htbp]
\centering
\footnotesize
\setlength{\tabcolsep}{2pt}
\begin{tabular}{@{}c|l@{\hspace{3pt}}rrrrr@{}}
\toprule
& Method
& PSNR$\uparrow$
& LPIPS$\downarrow$
& Combo.$\uparrow$
& Button F1$\uparrow$
& Camera.$\uparrow$ \\
\midrule

\multirow{3}{*}{%
  \rotatebox[origin=c]{90}{\scriptsize VPT}}
& MineWorld 700M
& 20.838 & 0.41269
& \textbf{59.41\%} & \textbf{55.95\%} & \textbf{46.19\%} \\

& Ours 688M ($2\times$)
& \textbf{21.050} & \textbf{0.40205}
& 57.65\% & 52.74\% & 43.16\% \\

& Ours 688M ($4\times$)
& 20.790 & 0.41323
& 59.28\% & 51.68\% & 43.68\% \\
\midrule

\multirow{3}{*}{%
  \rotatebox[origin=c]{90}{\scriptsize MineRL}}
& MineWorld 700M
& 17.363 & 0.47093
& 55.21\% & 46.49\% & \textbf{51.26\%} \\

& Ours 688M ($2\times$)
& \textbf{17.542} & \textbf{0.45803}
& \textbf{56.25\%} & \textbf{46.64\%} & 45.87\% \\

& Ours 688M ($4\times$)
& 17.412 & 0.45889
& 54.46\% & 45.37\% & 46.28\% \\
\bottomrule
\end{tabular}
\caption{Minecraft world prediction comparison with our $2\times$ and $4\times$ compression on shared held-out test sets.}
\label{tab:world_prediction}
\vspace{-10pt}
\end{table}
\paragraph{Minecraft World Prediction Comparison.}
Table~\ref{tab:world_prediction} compares MineWorld and
Ours ($2\times$) on two held-out test sets. Despite using fewer visual tokens, our model achieves higher PSNR and lower LPIPS on both VPT and MineRL datasets. On VPT, our model obtains 21.050\,dB PSNR and 0.40205 LPIPS, compared with 20.837\,dB and 0.41269 for MineWorld. On MineRL, the corresponding results are 17.541\,dB
and 0.45803, versus 17.363\,dB and 0.47093. Our model achieves higher visual prediction PSNR than MineWorld while using approximately half as many training frames (83M versus 160M). This result highlights the data efficiency of our compact joint representation, consistent with the strong reconstruction quality of our tokenizer.
\begin{figure}[h]
\centering
\includegraphics[width=0.5\textwidth]
{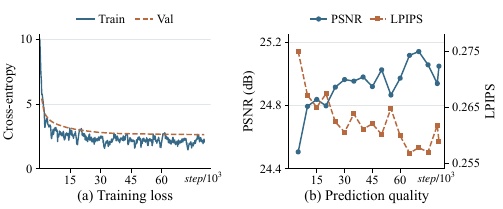}
\caption{AR training dynamics:
(a) training \& validation cross-entropy;
(b) validation PSNR \& LPIPS across training steps.}
\label{fig:ar_training_dynamics}
\vspace{-10pt}
\end{figure}

\begin{figure*}[t]
    \centering
    \includegraphics[width=\textwidth]{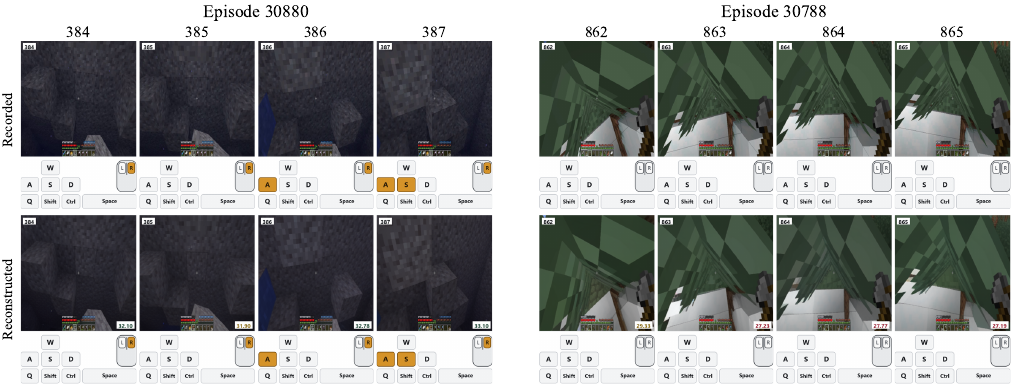}
    \caption{Joint frame--action reconstruction on two test clips,
    each containing four consecutive frames.
    Top: recorded frames and controls.
    Bottom: reconstructed frames and decoded controls.
    Filled keys and mouse buttons indicate active inputs;
    camera bins are omitted.}
\label{fig:joint_reconstruction_controls}
\end{figure*}
\paragraph{AR Training Dynamics.}
\label{sec:ar_dynamics}
Figure~\ref{fig:ar_training_dynamics} shows the training dynamics of our 688M autoregressive model using the frozen $2\times$ tokenizer. Training and validation cross-entropy decrease rapidly during the early stages, followed by smaller improvements
as training progresses. Validation CE gradually stabilizes, reaching its lowest recorded value of 2.6502 at step 80,000,
which determines our checkpoint selection.

Visual prediction quality follows a similar overall trend: validation PSNR increases, while LPIPS decreases. PSNR reaches 25.142\,dB at step 70,000, and the lowest LPIPS is 0.2568 at step 65,000. These metrics continue to fluctuate within the single training epoch shown here, suggesting that further training may yield additional gains. Even at this
training budget, the model already achieves competitive visual prediction quality and action prediction accuracy, motivating further scaling of the training budget and data.

\subsection{Efficiency Results}
We compare causal autoregressive decoding (Causal, AR), spatial diagonal decoding, and 3D diagonal decoding using the 688M model with 128 and 64 visual tokens per frame. Generation FPS includes autoregressive token generation and decoding the generated tokens into image frames. At a target frame rate of 20\,fps, the corresponding visual-token budgets are 2,560 tokens/s and 1,280 tokens/s, respectively.
\vspace{-15pt}
\begin{table}[htbp]
\centering\small
\setlength{\tabcolsep}{2pt}
\setlength{\aboverulesep}{0pt}
\setlength{\belowrulesep}{0pt}
\renewcommand{\arraystretch}{1.15}
\begin{tabularx}{\columnwidth}{@{}cXrrrr@{}}
\toprule
Tokens & Decoding & FPS $\uparrow$ & F1 $\uparrow$
& PSNR $\uparrow$ & FVD $\downarrow$ \\
\midrule
\multirow{3}{*}{128}
& Causal (AR)
& \cellcolor{TableBlue!3}0.4252
& \cellcolor{TableBlue!42}\textbf{46.48\%}
& \cellcolor{TableBlue!42}\textbf{17.4429}
& \cellcolor{TableBlue!42}\textbf{773.9038} \\
& Spatial diagonal
& \cellcolor{TableBlue!18}1.6120
& \cellcolor{TableBlue!18}44.42\%
& \cellcolor{TableBlue!18}16.7025
& \cellcolor{TableBlue!3}1464.6737 \\
& 3D diagonal
& \cellcolor{TableBlue!42}\textbf{14.4728}
& \cellcolor{TableBlue!3}42.82\%
& \cellcolor{TableBlue!3}16.6635
& \cellcolor{TableBlue!18}1304.1102 \\
\midrule
\multirow{3}{*}{64}
& Causal (AR)
& \cellcolor{TableBlue!3}0.8673
& \cellcolor{TableBlue!42}\textbf{45.37\%}
& \cellcolor{TableBlue!42}\textbf{17.4125}
& \cellcolor{TableBlue!42}\textbf{922.1020} \\
& Spatial diagonal
& \cellcolor{TableBlue!18}2.5015
& \cellcolor{TableBlue!3}32.92\%
& \cellcolor{TableBlue!3}16.0862
& \cellcolor{TableBlue!3}1462.6556 \\
& 3D diagonal
& \cellcolor{TableBlue!42}\textbf{18.6321}
& \cellcolor{TableBlue!18}43.42\%
& \cellcolor{TableBlue!18}16.5637
& \cellcolor{TableBlue!18}1377.5761 \\
\bottomrule
\end{tabularx}
\caption{Comparison of decoding schedules for the 688M model with 128 and 64 tokens per frame. Darker blue indicates better performance within each token-count; bold indicates the best result.}
\label{tab:decoding_comparison}
\vspace{-5pt}
\end{table}
\vspace{-5pt}
\paragraph{3D Diagonal Decoding Speedup.}
With 128 tokens per frame, 3D diagonal decoding achieves 14.47 FPS, approximately $9.0\times$ the throughput of spatial diagonal decoding, while improving FVD with
slightly lower F1 and PSNR. With 64 tokens, it achieves 18.63 FPS, approximately $7.4\times$ faster than spatial diagonal decoding, while improving F1, PSNR, and FVD.
These results suggest that the decoding schedule affects both throughput and quality. A possible explanation is that the 3D schedule provides more useful spatiotemporal conditioning, particularly
under stronger compression. Causal (AR) decoding nevertheless retains the best quality, highlighting the remaining speed--quality trade-off.

\subsection{Ablation Study}
\paragraph{Compression channels.}
Table~\ref{tab:paths} compares convolution-only,
Q-Former-only, and dual-channel compression.
Combining the two branches achieves the highest
validation and test PSNR at both token budgets,
suggesting that local aggregation and global
query-based refinement provide complementary
information. At $2\times$ compression, adding the Q-Former
improves validation and test PSNR over convolution-only
by 0.480 and 0.338\,dB, respectively. At 64 tokens, however, the gains narrow to 0.018 and 0.010\,dB.

One possible explanation is that stronger spatial compression gives each convolutional output a larger local receptive field. Given the strong spatial locality of images, this broader local coverage may already capture much of the information needed for reconstruction, leaving less additional benefit from global aggregation. The weaker Q-Former-only results further suggest the importance of retaining locality.
\definecolor{AblationHigh}{RGB}{242,203,164}
\definecolor{AblationMid}{RGB}{250,225,187}
\definecolor{AblationLow}{RGB}{255,246,220}
\begin{table}[htbp]
\centering\small
\setlength{\tabcolsep}{8pt}
\setlength{\aboverulesep}{0pt}
\setlength{\belowrulesep}{0pt}
\renewcommand{\arraystretch}{1.15}
\begin{tabular}{@{}lrrr}
\toprule
Compression Channel & Tokens & Val PSNR & Test PSNR \\
\midrule
Conv.\ + Q-Former & 128
& \cellcolor{AblationHigh}\textbf{29.130}
& \cellcolor{AblationHigh}\textbf{26.536} \\
Conv.\ only & 128
& \cellcolor{AblationMid}28.650
& \cellcolor{AblationMid}26.198 \\
Q-Former only & 128
& \cellcolor{AblationLow}27.796
& \cellcolor{AblationLow}25.456 \\
\midrule
Conv.\ + Q-Former & 64
& \cellcolor{AblationHigh}\textbf{27.002}
& \cellcolor{AblationHigh}\textbf{24.624} \\
Conv.\ only & 64
& \cellcolor{AblationMid}26.984
& \cellcolor{AblationMid}24.614 \\
Q-Former only & 64
& \cellcolor{AblationLow}24.703
& \cellcolor{AblationLow}22.796 \\
\bottomrule
\end{tabular}
\caption{Ablation of compression channels on tokenizer
reconstruction quality, measured by validation and
test PSNR (dB).}
\label{tab:paths}
\end{table}
\subsection{Visualization}
\label{sec:visualization}
Figure~\ref{fig:joint_reconstruction_controls}
shows joint frame--action reconstruction on two test clips. The left clip contains relatively regular scene geometry and changing button combinations. Our tokenizer preserves the scene structure and recovers the associated controls, achieving a mean frame-wise PSNR of 32.47\,dB.

The right clip contains camera motion without active buttons while the mean reconstruction PSNR decreases to 27.88\,dB. This difference may partly reflect the greater visual variation caused by
rapid viewpoint changes, which introduces shifting textures and newly visible regions. Camera discretization also provides only a coarse description of these changes, potentially limiting the precision.
\vspace{-5pt}
\section{Conclusion}
We presented a joint visual--action representation
for Minecraft world modeling and policy learning.
Our tokenizer supports $2\times$ and $4\times$
compression while preserving a regular spatial grid
and near-perfect action reconstruction.
With approximately half the baseline's training
frames, autoregressive prediction achieves higher
visual quality and competitive action accuracy.
Combining $2\times$ compression with spatiotemporal
diagonal decoding reaches 14.5 FPS. and 18.6 FPS with $4\times$ compression, approaching the 20 FPS target for real-time streaming.

\section*{LLM Usage Statement}
OpenAI Codex assisted with literature discovery,
manuscript editing, plotting, and analysis scripts.
Experimental measurements came from the authors'
training and evaluation runs. The authors take
responsibility for all claims, references, code,
figures, and results.

{\small
\bibliographystyle{ieeenat_fullname}
\bibliography{references}
}
\end{document}